%% file: main.tex
\pdfoutput=1
\documentclass{article}

\usepackage[T1]{fontenc}
\usepackage{microtype}
\usepackage{graphicx}
\usepackage{booktabs}
\usepackage{array}
\usepackage{xcolor}
\usepackage{hyperref}

\usepackage[preprint]{icml2027}

\usepackage{amsmath}
\usepackage{amssymb}
\usepackage{amsthm}
\usepackage[capitalize,noabbrev]{cleveref}

\DeclareMathOperator{\Cov}{Cov}

\icmltitlerunning{When Do Spatial Relations Become Predictable in Diffusion Models?}

\renewcommand{\paragraph}[1]{\vspace{0.7mm}\noindent\textbf{#1}}
\definecolor{inkblue}{HTML}{155DA4}
\hypersetup{colorlinks=true,citecolor=inkblue,linkcolor=inkblue,urlcolor=inkblue}
\newcommand{\matched}[1]{\textcolor{inkblue}{#1}}
\definecolor{rust}{HTML}{A64211}
\newcommand{\blueval}[1]{{\color{inkblue}\bfseries\boldmath #1}}
\newcommand{\keyval}[1]{{\color{rust}\bfseries\boldmath #1}}
\newcommand{\gapplot}[4]{%
\begingroup\setlength{\unitlength}{1.23pt}%
\begin{picture}(72,6)(-36,-3)
\color{black!18}\put(-35,0){\line(1,0){70}}
\color{black!55}\put(0,-4){\line(0,1){8}}
\color{#1}\linethickness{1.05pt}
\put(#2,0){\line(1,0){#4}}\put(#3,0){\makebox(0,0){\rule[-2pt]{4pt}{4pt}}}
\end{picture}\endgroup}
\makeatletter
\newcommand{\tracebars}[2]{\begingroup\color{#1}\def\barlist{#2}%
\@for\traceheight:=\barlist\do{\rule[-1pt]{1.65pt}{\traceheight pt}\kern.37pt}%
\endgroup}
\makeatother
\begin{document}
\setlength{\abovedisplayskip}{5pt plus 1pt minus 1pt}
\setlength{\belowdisplayskip}{5pt plus 1pt minus 1pt}

\twocolumn[
\vspace{-30pt}
\noindent
{\includegraphics[height=24pt]{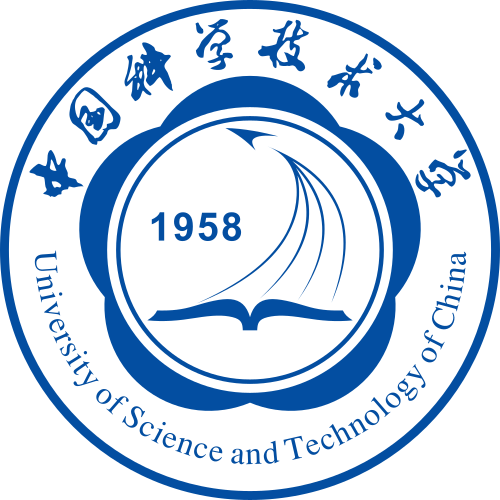}}
\vspace{4pt}
\icmltitle{When Do Spatial Relations Become Predictable in Diffusion Models?}

  \icmlsetsymbol{corr}{*}

  \begin{icmlauthorlist}
    \icmlauthor{Song Yan}{ustc}
    \icmlauthor{Wei Zhai}{ustc,corr}
    \icmlauthor{Zixun Fang}{ustc}
    \icmlauthor{Yawen Shao}{ustc} \\
    \icmlauthor{Chenfeng Wang}{ustc,liauto}
    \icmlauthor{Tao Zhang}{hust}
    \icmlauthor{Min Li}{xian,corr}
    \icmlauthor{Zheng-Jun Zha}{ustc}
  \end{icmlauthorlist}
  \vspace{-2pt}
  \centerline{\small Code: \href{https://github.com/Shawn-CodeDev/SpatialPredictability}{\texttt{https://github.com/Shawn-CodeDev/SpatialPredictability}}}

  \icmlaffiliation{ustc}{University of Science and Technology of China;}
  \icmlaffiliation{liauto}{LiAuto Inc.;}
  \icmlaffiliation{hust}{Huazhong University of Science and Technology;}
  \icmlaffiliation{xian}{Xi'an High-tech Research Institute}

  \icmlcorrespondingauthor{Wei Zhai}{wzhai056@ustc.edu.cn}
  \icmlcorrespondingauthor{Min Li}{proflimin@163.com}

\icmlkeywords{Text-to-Image Diffusion, Spatial Relations, Temporal Generalization, Representation Learning}

  \vskip 0.12in
]

\printAffiliationsAndNotice{\textsuperscript{*}Corresponding authors.\\}

\input{sections/00_abstract}

\input{sections/01_intro}
\input{sections/02_related_work}
\input{sections/03_method}

\input{sections/04_experiments}

\input{sections/05_conclusion}

\clearpage
\setlength{\textfloatsep}{3.5pt plus 1pt minus 1pt}
\renewcommand{\arraystretch}{1}
\setlength{\belowcaptionskip}{0pt}
\setlength{\abovecaptionskip}{2pt}
\section*{AI Use Statement}
We used language model assistants for experimental design, implementation, analysis of stored trajectories, figure preparation, and manuscript revision. The authors are responsible for verifying all results and claims in this work.

\section*{Impact Statement}
Predicting spatial errors early in denoising can reduce the cost of selecting images that satisfy relational prompts. Because spatial labels inherit errors from the underlying detector, repeated selection could systematically favor canonical layouts while rejecting valid but unusual compositions. Reporting omissions, reversals, and ambiguous separations separately helps surface these failure modes.

\bibliography{references}
\bibliographystyle{icml2027}

\input{sections/06_appendix}

\end{document}

%% file: sections/00_abstract.tex
\begin{abstract}
Understanding how visual information emerges and evolves during generation is essential to explaining how diffusion models work and reducing inference costs. Researchers often track this process by predicting final outcomes from intermediate representations. Prediction accuracy, however, depends on both the representation and how it is read out. We study spatial relations using a framework that separates these two factors. Transferring fixed predictors across denoising steps shows that early gains in spatial predictability largely arise as the evolving representations become easier to read. The signal distinguishing final layouts is stronger in the text stream of SD3.5-Medium and the image stream of FLUX.1-dev. Late in FLUX.1-dev, two readouts of identical activations follow markedly different trajectories, ending 19.55 percentage points apart in accuracy. These findings show how denoising stage, modality, and readout choice jointly shape our ability to track spatial representations and anticipate generation outcomes.
\end{abstract}

%% file: sections/01_intro.tex
\section{Introduction}
\label{sec:intro}

Diffusion models progressively transform high-dimensional random variables into images with rich semantic and spatial structure \citep{ho2020denoising,lipman2023flow,esser2024scaling}. As generation proceeds, properties of the final image become apparent in the model's internal representations. When and in what form these properties become predictable is a fundamental question about how diffusion models generate images. The answer also bears on inference efficiency and control: early predictions could help detect errors, select promising trajectories, and guide interventions before generation is complete \citep{xu2025goodseed,qi2026noises,chen2026seeds}.

\begin{figure*}[!t]
  \centering
  \includegraphics[width=0.96\textwidth]{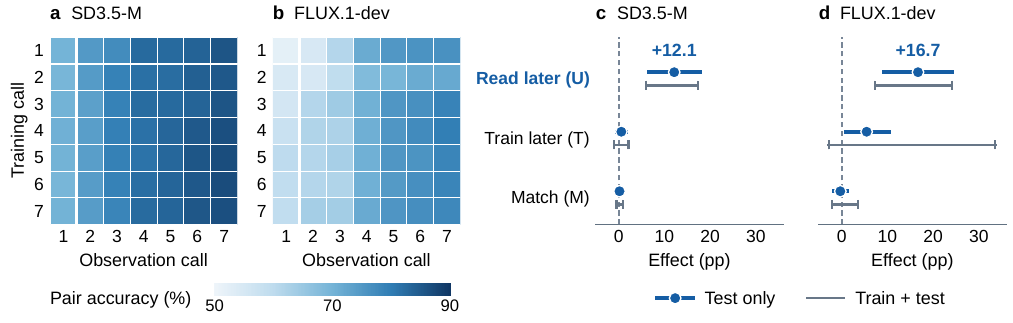}
  \caption{\textbf{Spatial predictability across denoising steps.} \textbf{(a,b)} Predictor transfer across calls 1--7 on 120 SD3.5-M and 81 FLUX.1-dev independent prompts. Rows index the training call and columns the observation call; color encodes pair accuracy (\%), darkening across columns along every row. \textbf{(c,d)} Effects over calls 2--7 in percentage points for reading later ($U$), training later ($T$), and matching calls ($M$), with 95\% intervals from test-prompt resampling (blue) and joint train-plus-test refitting (gray). Both models gain clearly from observing later states with fixed predictors.}
  \label{fig:hero}
\end{figure*}

Yet measuring when structure forms is treacherous, and flawed metrics can mislead both scientific claims and inference-time interventions. Prior work trains step-specific probes or scores intermediate attention to decide when concepts emerge, when they fade, and when to steer or prune trajectories \citep{tang2023daam,dahary2026context,guo2026probeselect}. Treating such curves as direct readouts of the model state overlooks two severe confounds: retraining a predictor at each step mixes clearer states with changing classifiers, while even a fixed readout can drop late and falsely imply forgotten information when another readout of identical activations still recovers it. Without separating representation evolution from measurement, these curves remain deeply misleading.

We study spatial relations because they depend on both object identity and relative position. Reversing a relation can leave object categories, counts, and distances unchanged, allowing us to distinguish recognition of the objects from representation of the structure between them \citep{yiflach2026steer}. We compare trajectories that share a prompt but yield different outcomes. By controlling for missing objects, we can assess how well internal representations distinguish final layouts while limiting the influence of prompt priors and object presence.

We first separate the evolving representation from the predictor by varying training and observation steps independently (\Cref{fig:hero}). Moving observation from step 2 to step 7 raises mean pairwise accuracy by 12.14 percentage points on SD3.5-Medium (SD3.5-M) \citep{stabilityai2024sd35} and 16.70 points on FLUX.1-dev (FLUX) \citep{bfl2024flux}, while training-step gains depend more strongly on training sample and predictor capacity.

We next examine how this signal is distributed across modalities. In dual-stream transformers, cross-modal updates let text representations adapt to the image. Recombining image queries and text keys across trajectories reveals opposite dominant streams: contextual text keys in SD3.5-M, and image queries in FLUX.

Readout choice also shapes what we infer about late dynamics. From identical activations, we compare local per-patch noun preferences against the relative position of each noun's attention center. Both improve early yet diverge late in FLUX, ending 19.55 percentage points apart (\Cref{fig:readability}); one falling score thus does not prove spatial evidence was lost.

Finally, early predictability enables trajectory selection: scoring four trajectories after the first quarter of denoising raises success over random selection from 22.07\% to 44.14\% on SD3.5-M and from 20.12\% to 32.03\% on FLUX using only 43.75\% of full sampling calls.

In summary, our contributions are threefold:
\begin{itemize}\setlength{\itemsep}{1pt}\setlength{\parskip}{0pt}
  \item \textbf{Separating state evolution from probing.} Our same-prompt transfer framework isolates representation gains from step-specific retraining.
  \item \textbf{Exposing modality and readout dependence.} Stream swaps reveal opposite dominant modalities across dual-stream models, and dual readouts separate measurement drift from lost information.
  \item \textbf{Validating compute-efficient early selection.} A training-free single-block readout at quarter compute lifts best-of-four success well above random selection.
\end{itemize}

%% file: sections/02_related_work.tex
\section{Related Work}
\label{sec:related}

\paragraph{Diffusion representation learning.}
Prior attention studies inspect single-image peaks that can reflect prompt bias \citep{hertz2023p2p,tang2023daam}, vary captions on one image rather than comparing opposite outcomes of one caption \citep{yiflach2026steer}, or apply spatial guidance that alters the trajectory \citep{luo2024readout,rastegar2025infsplign}; our protocol instead keeps both prompt and trajectory fixed. \citet{dahary2026context} find that answers decoded from text tokens degrade late. We test in \Cref{sec:readout} and \Cref{sec:pooling} whether that evidence \citep{li2026registers} vanishes or stays readable under another readout.

\paragraph{Temporal emergence and reachability.}
A second line of work probes \emph{when} structure emerges through perturbation \citep{georgiev2023journey,li2024critical,tinaz2025emergence,wang2026circuits}, measuring when trajectories stay editable rather than when unperturbed outcomes become predictable. HEaD+ reachability \citep{betti2026head} tracks redirectability and can rise while original pairs stay equally hard to rank; time-averaged \citep{dahary2026context} and pooled-step \citep{baek2026omission} probes mix observation with fitting time. Adapting temporal generalization \citep{king2014temporal}, we instead evaluate frozen predictors across steps on fixed pairs (\Cref{sec:transfer}).

\paragraph{Inference-time selection and seed scoring.}
Finally, early spatial predictability connects to inference-time scaling via noise optimization \citep{guo2024initno}, verifier-guided search \citep{ma2025scalinginference,singhal2025fk}, and early quality predictors \citep{xu2025goodseed,guo2026probeselect,qi2026noises,saxena2026fortuna}. Lightweight attention scores avoid image decoding, yet pooled token mass \citep{zhang2026coretoken} and row entropy \citep{mcdermott2026liveseed} are reflection-invariant and tie on reversals, motivating the directed readouts in \Cref{sec:readout}.

%% file: sections/03_method.tex
\begin{figure*}[!t]
  \centering
  \includegraphics[width=0.96\textwidth]{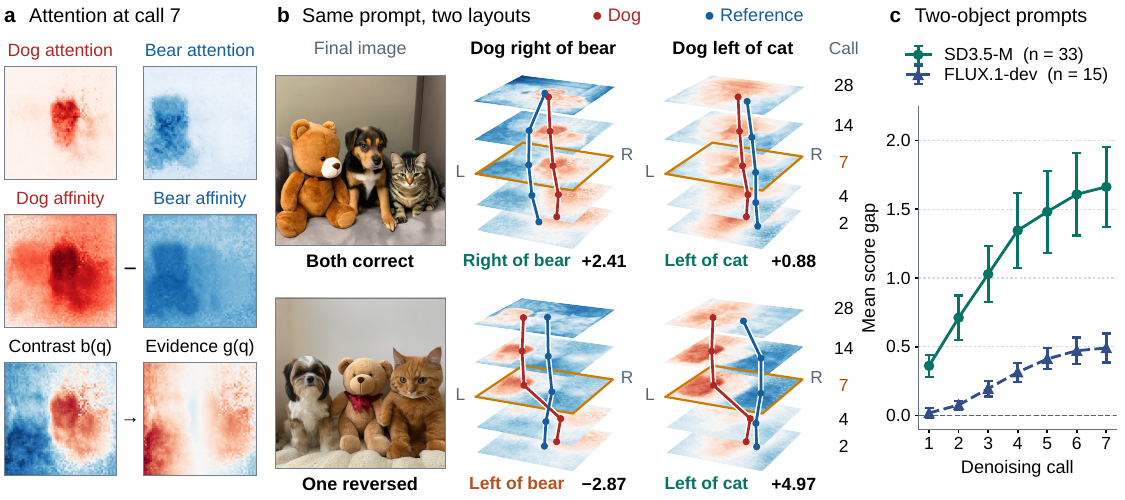}
  \caption{\textbf{How spatial attention separates trajectories sharing the same prompt.} Using the three-object prompt ``\emph{A photo of a dog sitting to the right of a teddy bear, with a cat on the far right. All three sit in a row},'' \textbf{(a)} shows call-7 attention, log affinities, contrast $b(q)$ (red: dog, blue: bear), and directional evidence $g(q)$ (red: supports, blue: conflicts), whose spatial mean gives $S_{\rm pos}$. \textbf{(b)} Two SD3.5-M trajectories across calls (call 7 framed in orange; lines track attention centers): both favor \emph{dog right of bear} at call 4 before diverging by call 7 ($+2.41$ vs.\ $-2.87$), while \emph{dog left of cat} stays positive in both ($+0.88$ vs.\ $+4.97$). \textbf{(c)} Mean score gap (successes minus layout failures, $\pm$SE) on independent two-object development prompts.}
  \label{fig:method}
\end{figure*}

\section{Measuring Spatial Predictability}
\label{sec:method}

Motivated by the confounds in prior probing, temporal, and seed-scoring work (\Cref{sec:related}), we build our framework in four steps: defining same-prompt trajectory metrics, extracting two single-block readouts (\Cref{sec:readout}), linearizing one to swap queries and keys across trajectories (\Cref{sec:roles}), and crossing training and observation steps (\Cref{sec:transfer}).

\subsection{Ranking Pairs and Selecting One Image}

For each prompt $c$, we generate four trajectories from four noise seeds via deterministic sampling, calling each denoising step a \emph{call} $j$. Each trajectory (draw) $k$ yields one final image ($Y_k=1$ if both objects obey the relation, $0$ otherwise). Because all four trajectories share the same prompt, pairing successes against failures cancels prompt priors. Prompt $c$ is \emph{informative} if $\mathcal P_c=\{(a,b):Y_a=1,Y_b=0\}$ is nonempty; a correct ranking scores one and a tie half:
\begin{equation}
 A_c=\frac{1}{|\mathcal P_c|}\sum_{(a,b)\in\mathcal P_c}
 \left(\mathbb I[S_a>S_b]+\tfrac12\mathbb I[S_a=S_b]\right).
 \label{eq:acc}
\end{equation}
Pair accuracy averages $A_c$ equally across informative prompts so a pool with two successes does not outweigh a pool with one. To remove omissions, layout-only comparisons retain only failures where both objects appear.

Pair accuracy measures whether a score orders trajectories well, yet inference must return one image across all prompts, including pools where all four draws succeed or fail. Under best-of-four trajectory selection, a uniform draw succeeds with rate $p=\mathbb E[Y_k]$, and the pool contains a success with oracle rate $C_4=\Pr(\max_k Y_k=1)$. Picking the top draw $I_j$ at call $j$ (uniform tie breaking) gives $D_4(j)=\mathbb E[Y_{I_j}]$, which can rise with $j$ at fixed $p$ and $C_4$.

\subsection{Two Spatial Readouts of One Attention Block}
\label{sec:readout}

To separate representation loss from readout choice, we extract two directed spatial scores from the exact same attention block.

\paragraph{Local noun preference (logit contrast).}
Our first score asks which noun each spatial location locally prefers. Let $Q_{h,q}$ be the image query at location $q$ in head $h$ of width $d_h$, and let $K_{h,\tau}$ be the key for token $\tau$ in noun span $T$. To pool multi-token nouns before softmax normalization, we aggregate token affinities via the log-mean-exponential:
\begin{equation}
  \ell_h(q, T) = \log\!\left(\frac{1}{|T|}\sum_{\tau \in T}\exp\!\left(\frac{\langle Q_{h,q}, K_{h,\tau}\rangle}{\sqrt{d_h}}\right)\right).
  \label{eq:lme}
\end{equation}
Subtracting $\ell_h(q,T_{\rm ref})$ from $\ell_h(q,T_{\rm tgt})$ cancels the shared softmax denominator at $q$, leaving local noun preference $b_h(q)=\ell_h(q,T_{\rm tgt})-\ell_h(q,T_{\rm ref})$ (\Cref{fig:method}). Let $u_\delta(q)$ be the spatial coordinate along the requested direction $\delta$ (increasing left to right for \emph{right of}), centered to zero mean and scaled to unit mean absolute value. Averaging the local product $g(q)=2u_\delta(q)H^{-1}\sum_h(b_h(q)-\bar b_h)$ across locations yields our first score:
\begin{equation}
 S_{\rm pos}=\frac{2}{H}\sum_h\Cov_q(u_\delta,b_h).
 \label{eq:readouts}
\end{equation}
Intuitively, when patches on the requested side ($u_\delta(q)>0$) favor the target noun ($b_h(q)$ higher), this spatial covariance is positive; swapping nouns or reversing $\delta$ flips its sign. Early sign alone, however, is too coarse: in \Cref{fig:method}(b), both trajectories of the three-object prompt still favor \emph{dog right of bear} at call 4 before diverging by call 7 ($+2.41$ vs.\ $-2.87$), while the failing layout simultaneously keeps \emph{dog left of cat} strongly positive ($+4.97$). Panel (c) tracks the widening mean gap across two-object prompts; because outliers skew means, pair accuracy measures ordering reliability.

\paragraph{Projected attention centroids (displacement).}
Rather than weighting every image patch equally, our second readout weights locations by how much attention each noun actually receives. Let $a_T(q)$ be the joint image--text softmax attention to noun span $T$, averaged over tokens and $H$ heads. Normalizing $a_T(q)$ across locations gives each noun's attention distribution, whose weighted mean along $u_\delta(q)$ is its attention center; their difference is projected displacement \citep{rastegar2025infsplign}:
\begin{equation}
 S_{\rm disp}=\sum_q u_\delta(q)
 \left(\frac{a_{\rm tgt}(q)}{\sum_p a_{\rm tgt}(p)}
      -\frac{a_{\rm ref}(q)}{\sum_p a_{\rm ref}(p)}\right).
 \label{eq:disp}
\end{equation}
Unlike undirected Euclidean centroid distance, which measures separation alone and stays invariant when the nouns swap, $S_{\rm disp}$ flips sign under mirror reversal.

\paragraph{Why the two readouts can disagree.}
Although $S_{\rm pos}$ and $S_{\rm disp}$ read identical activations, they weight foreground and background differently. Adding a shared location-dependent offset to both nouns' logits cancels in $b_h(q)$ yet shifts softmax weights toward high-attention object regions. Conversely, a background patch paying minimal attention to either noun can still hold a noisy local preference, perturbing $S_{\rm pos}$ while barely moving $S_{\rm disp}$.

\subsection{Disentangling Image Queries and Text Keys}
\label{sec:roles}

The two readouts above measure how strongly a block predicts the layout, but not which dual-stream pathway carries that signal. Because $S_{\rm pos}$ couples queries and keys nonlinearly through the log-mean-exponential, we cannot swap streams directly. Replacing the log-mean-exponential with the mean logit over each noun span (identical for single-token nouns) linearizes the score: since $\sum_q u_\delta(q)=0$, it factorizes into a pure image moment $x_h$ and a target-minus-reference key difference $t_h$:
\begin{equation}
 S_{\rm mean}=\frac{2}{H}\sum_h
       \frac{x_h^\top t_h}{\sqrt{d_h}},
 \quad x_h=\frac{1}{N}\sum_q u_\delta(q)Q_{h,q},
 \label{eq:moment}
\end{equation}
with $N$ image queries; writing $s(x,t)$ lets us pair one draw's image moment with another's text keys.

\begin{figure*}[!t]
\centering
\includegraphics[width=0.96\textwidth]{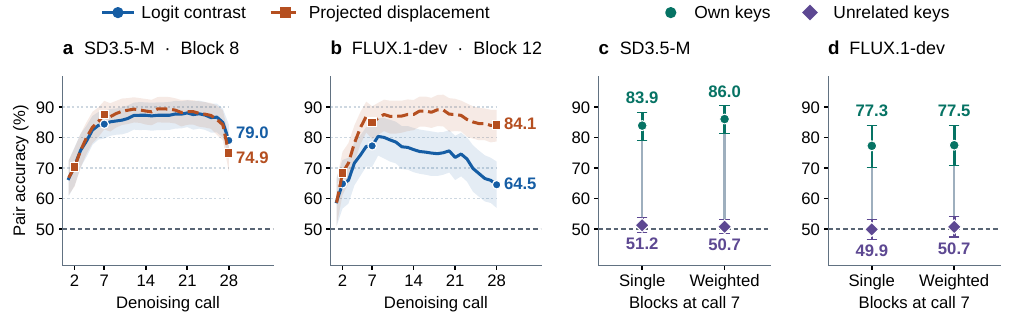}
\caption{\textbf{Two readings of one block diverge late in denoising.} \textbf{(a,b)} Pair accuracy across all 28 calls on 120 SD3.5-M and 81 FLUX informative prompts; markers identify calls 2, 7, and 28. \textbf{(c,d)} Call-7 mean-logit accuracy with each draw's own keys versus keys from another prompt sharing the direction but neither noun, at one selected block and across blocks with frozen weights. Bands and bars give pointwise 95\% intervals; dashed lines mark chance.}
\label{fig:readability}
\end{figure*}

\paragraph{Same direction, unrelated objects.}
We first verify that $s(x,t)$ captures noun-specific binding rather than a generic directional bias. Holding each draw's queries and axis fixed at call 7, we substitute keys $t$ from a same-fold donor sharing the direction and neither object, matching draw, block, and head indices across 100 permutations.

\paragraph{Same words, different images.}
Even when the prompt wording is fixed, dual-stream blocks update text keys using image context. To compare query and key contributions fairly without letting either candidate serve as its own reference, we pair each success $a$ and failure $b$ with an unused third draw $r$ of the same prompt:
\begin{equation}
\begin{aligned}
 \Delta_Q &= s(x_a,t_r)-s(x_b,t_r),\\
 \Delta_K &= s(x_r,t_a)-s(x_r,t_b).
\end{aligned}
\label{eq:shared}
\end{equation}
Here $\Delta_Q$ varies only image queries against a shared text key $t_r$, while $\Delta_K$ varies only contextual text keys against a shared image moment $x_r$. We score each sign via \Cref{eq:acc} and average over both unused draws regardless of label; since the swap is post hoc, final images stay fixed.

\subsection{Crossing Training and Observation Times}
\label{sec:transfer}

To separate representation evolution from predictor training across the full network, we combine all blocks via a one-weight-per-block logistic predictor on $S_{\rm pos}$. Let $A_{ij}$ be pair accuracy when a probe fitted at call $i$ reads call $j$ with frozen preprocessing and weights: rows fix the probe across steps, while columns fix the state across training calls.

Because call 1 operates at extreme noise, we report it separately and summarize early denoising (calls 2--7) using row means $r_i$ and column means $c_j$:
\begin{equation}
\begin{aligned}
 T &= r_7-r_2, \qquad U = c_7-c_2,\\
 M &= \tfrac16\sum_{i=2}^7 A_{ii}
       -\tfrac1{30}\sum_{i\ne j} A_{ij}.
\end{aligned}
\label{eq:effects}
\end{equation}
Intuitively, $T$ measures the gain from training later, $U$ measures the gain from observing later, and $M$ measures any bonus for matching training and test calls. Because every row and column enters both averages in $M$ equally, additive shifts cancel, so one noisy early training row can inflate $T$ even when $M$ is negligible.

\setlength{\textfloatsep}{6.0pt plus 1pt minus 1pt}
\renewcommand{\arraystretch}{1.12}
\begin{table}[!b]
\centering
\caption{\textbf{How much does the training sample matter?} Effects in points with 95\% intervals. Test resamples evaluation prompts, Train resamples development prompts and refits, and Joint does both independently; calls 3--7 exclude call 2 on both axes.}
\label{tab:refits}
\footnotesize
\setlength{\tabcolsep}{0pt}
\begin{tabular*}{\columnwidth}{@{\extracolsep{\fill}}lccc@{}}
\toprule
SD3.5-M & Train $T$ & Read $U$ & Match $M$\\
\cmidrule(l){2-4}
Calls 2--7 & $+0.58$ & \blueval{+12.14} & $+0.18$\\
\quad Test & $[-0.46,1.69]$ & $[6.67,17.69]$ & $[-0.29,0.64]$\\
\quad Train & $[-0.29,1.44]$ & $[10.30,12.48]$ & $[-0.27,0.58]$\\
\quad Joint & $[-1.02,2.15]$ & $[6.03,17.26]$ & $[-0.48,0.87]$\\
\addlinespace[2pt]
Calls 3--7 & $+0.58$ & \blueval{+7.39} & $-0.04$\\
\quad Joint & $[-0.75,1.53]$ & $[2.64,12.03]$ & $[-0.45,0.73]$\\
\midrule
FLUX & Train $T$ & Read $U$ & Match $M$\\
\cmidrule(l){2-4}
Calls 2--7 & $+5.47$ & \blueval{+16.70} & $-0.28$\\
\quad Test & $[0.86,10.34]$ & $[9.34,24.25]$ & $[-1.67,1.18]$\\
\quad Train & $[-1.89,33.05]$ & $[10.39,20.11]$ & $[-1.36,3.29]$\\
\quad Joint & $[-2.83,33.63]$ & $[7.27,24.18]$ & $[-2.09,3.61]$\\
\addlinespace[2pt]
Calls 3--7 & $+0.06$ & \blueval{+15.49} & $+0.10$\\
\quad Joint & $[-5.00,8.60]$ & $[6.95,20.89]$ & $[-1.69,1.48]$\\
\bottomrule
\end{tabular*}
\end{table}

\begin{table*}[!t]
\centering
\caption{\textbf{Observation gains persist across training samples and probe capacities.} Top, five-fold pair accuracy (\%) on new prompts for block-linear probes across training rows and observation columns; blue marks matched calls. Bottom, effects over calls 2--7 in points with 95\% prompt intervals at fixed out-of-fold predictions; $\Delta T$ subtracts the block-linear training effect.}
\label{tab:capacity}
\footnotesize
\setlength{\tabcolsep}{0pt}
\renewcommand{\arraystretch}{1.14}
\begin{tabular*}{\textwidth}{@{\extracolsep{\fill}}c*{14}{c}@{}}
\toprule
& \multicolumn{7}{c}{SD3.5-M observation call} & \multicolumn{7}{c}{FLUX observation call}\\
\cmidrule(lr){2-8}\cmidrule(l){9-15}
Fit & 1 & 2 & 3 & 4 & 5 & 6 & 7 & 1 & 2 & 3 & 4 & 5 & 6 & 7\\
\midrule
1 & \matched{68.0} & 73.3 & 78.0 & 80.3 & 81.7 & 83.5 & 84.9 & \matched{61.4} & 68.0 & 72.5 & 78.6 & 82.5 & 83.7 & 82.8\\
2 & 69.1 & \matched{73.5} & 79.2 & 80.6 & 82.4 & 82.6 & 84.7 & 58.0 & \matched{68.2} & 72.2 & 79.1 & 83.8 & 87.7 & 86.7\\
3 & 67.8 & 72.4 & \matched{77.4} & 80.6 & 82.5 & 84.1 & 84.3 & 58.2 & 66.0 & \matched{71.2} & 77.4 & 84.0 & 85.8 & 86.7\\
4 & 68.8 & 72.6 & 77.9 & \matched{81.2} & 82.8 & 84.4 & 84.9 & 59.8 & 67.0 & 72.2 & \matched{78.8} & 83.4 & 86.0 & 85.8\\
5 & 69.4 & 73.3 & 77.7 & 81.7 & \matched{83.3} & 84.9 & 85.6 & 58.5 & 68.2 & 71.3 & 77.8 & \matched{84.4} & 85.6 & 86.0\\
6 & 69.4 & 74.5 & 77.2 & 81.9 & 83.5 & \matched{84.4} & 86.1 & 60.1 & 69.4 & 73.3 & 77.9 & 84.1 & \matched{85.9} & 85.3\\
7 & 69.7 & 74.0 & 77.5 & 81.6 & 83.2 & 84.6 & \matched{85.8} & 61.0 & 69.9 & 73.7 & 78.4 & 84.8 & 84.8 & \matched{85.7}\\
\bottomrule
\end{tabular*}
\par\smallskip
\begin{tabular*}{\textwidth}{@{\extracolsep{\fill}}ll*{4}{c}@{}}
Generator & Probe & $T$ & $U$ & $M$ & $\Delta T$\\
\midrule
SD3.5-M & Block linear & $+0.59\,[-0.29,1.54]$ & \blueval{$+11.83$}\,$[6.41,17.30]$ & $+0.16\,[-0.32,0.63]$ & ---\\
 & Head linear & $+0.67\,[-0.13,1.46]$ & \blueval{$+12.26$}\,$[6.84,17.63]$ & $+0.09\,[-0.27,0.45]$ & $+0.08\,[-0.97,1.06]$\\
 & Block MLP & \keyval{$+3.86$}\,$[1.18,6.74]$ & \blueval{$+12.69$}\,$[8.00,17.58]$ & $+0.84\,[-0.15,1.81]$ & \keyval{$+3.27$}\,$[0.54,6.13]$\\
\addlinespace[3pt]
FLUX & Block linear & $-0.10\,[-2.19,2.01]$ & \blueval{$+17.92$}\,$[10.89,25.31]$ & $-0.11\,[-1.12,0.95]$ & ---\\
 & Head linear & $+1.11\,[-1.77,3.98]$ & \blueval{$+21.71$}\,$[14.57,29.15]$ & $-1.00\,[-1.97,-0.01]$ & $+1.22\,[-2.08,4.51]$\\
 & Block MLP & $+0.28\,[-4.57,4.96]$ & \blueval{$+16.73$}\,$[10.04,23.73]$ & $+0.31\,[-0.97,1.54]$ & $+0.38\,[-3.42,4.04]$\\
\bottomrule
\end{tabular*}
\end{table*}

%% file: sections/04_experiments.tex
\section{Experiments}
\label{sec:experiments}

\begin{table*}[!t]
\centering
\caption{\textbf{Text keys dominate in SD3.5-M, while image queries dominate in FLUX.} Call-7 pair accuracy (\%) on $n$ informative prompts. Own uses native mean logits; only queries vary in $Q$, and only keys vary in $K$. Layout requires both objects in the failure. The plot shows $Q-K$ at the selected block with a 95\% interval on a $[-35,+35]$-point scale centered at zero; the last column averages within-block gaps across depth.}
\label{tab:swap}
\footnotesize
\renewcommand{\arraystretch}{1.20}
\setlength{\tabcolsep}{0pt}
\begin{tabular*}{\textwidth}{@{\extracolsep{\fill}}llccccccc@{}}
\toprule
Model & Failures & $n$ & Own & Vary $Q$ & Vary $K$ & $Q-K$ [95\% CI] & \textcolor{rust}{Keys}\hspace{18pt}\textcolor{inkblue}{Queries} & Mean $Q-K$ [95\% CI]\\
\midrule
SD3.5-M & All &120&83.89&67.47&\keyval{86.01}&\keyval{$-18.54$}\,$[-23.99,-13.13]$&\gapplot{rust}{-23.99}{-18.54}{10.86}&$-14.38\,[-18.42,-10.48]$\\
& Layout &87&85.25&70.45&\keyval{85.82}&\keyval{$-15.37$}\,$[-22.32,-8.86]$&\gapplot{rust}{-22.32}{-15.37}{13.46}&$-14.37\,[-19.16,-9.67]$\\
\addlinespace[3pt]
FLUX & All &81&77.26&\blueval{78.34}&57.10&\blueval{$+21.24$}\,$[13.63,29.01]$&\gapplot{inkblue}{13.63}{21.24}{15.38}&$+6.14\,[2.30,9.87]$\\
& Layout &67&74.63&\blueval{75.50}&52.05&\blueval{$+23.45$}\,$[13.93,32.71]$&\gapplot{inkblue}{13.93}{23.45}{18.78}&$+5.10\,[0.44,9.30]$\\
\bottomrule
\end{tabular*}
\end{table*}

\begin{table}[!t]
\centering
\caption{\textbf{Do clear direction errors show the same gain?} $U$ in points with 95\% intervals. A clear error meets another direction threshold, and Opposite requires an exact reversal; below, the same $n$ prompts qualify throughout.}
\label{tab:layouts}
\footnotesize
\setlength{\tabcolsep}{0pt}
\begin{tabular*}{\columnwidth}{@{\extracolsep{\fill}}lcccc@{}}
\toprule
&\multicolumn{2}{c}{SD3.5-M}&\multicolumn{2}{c}{FLUX}\\
\cmidrule(lr){2-3}\cmidrule(l){4-5}
Failures & $n$ & $U$ & $n$ & $U$\\
\midrule
Both present &87&\blueval{$14.91$}\,$[8.84,21.33]$&67&\blueval{$19.94$}\,$[10.30,29.62]$\\
Clear error &60&\blueval{$12.22$}\,$[5.00,20.42]$&46&\blueval{$25.79$}\,$[12.80,38.68]$\\
Opposite &30&$5.28\,[-2.50,15.00]$&24&\blueval{$28.01$}\,$[15.05,42.36]$\\
\midrule
\multicolumn{5}{@{}l}{\emph{Prompts informative at every threshold below}}\\
$\tau=0.4$ &100&$11.57\,[5.56,17.68]$&66&$18.62\,[10.40,26.75]$\\
$\tau=0.5$ &100&$11.74\,[5.65,17.86]$&66&$17.57\,[9.07,25.80]$\\
$\tau=0.6$ &100&$10.75\,[4.12,17.46]$&66&$19.04\,[10.92,27.13]$\\
\bottomrule
\end{tabular*}
\end{table}

We evaluate SD3.5-M and FLUX across their 28-call Euler schedules. Each prompt places one object to the left, right, above, or below another; we generate four $1024\times1024$ images per prompt and verify the relation via GenEval \citep{ghosh2023geneval} (\Cref{app:repro}).

\paragraph{Development and independent evaluation.}
The 100 GenEval position prompts yield 47 informative prompts on SD3.5-M and 23 on FLUX, which we use strictly to fit transfer probes and scan blocks. Before generating the evaluation set, we fix the probes, operating blocks (8 on SD3.5-M and 12 on FLUX), four seeds per prompt, and planned tests of $T$ and $U$.

Our independent set contains 256 direction-balanced prompts with unique unordered object pairs absent from earlier spatial panels and, accounting for inverse wording, disjoint from GenEval's training and test lists. It yields 120 informative prompts on SD3.5-M and 81 on FLUX, held fixed across calls within each model.

\paragraph{Paired inference.}
We run two-sided prompt-level $t$ tests with Holm correction across the four planned comparisons. The 27 readout and stream-exchange tests form a separate Holm family (\Cref{app:temporal}). Unless noted, pointwise 95\% intervals use 10,000 paired prompt resamples at fixed predictions, keeping each prompt's draws and calls together.

\subsection{When Does a Later Observation Help?}
\label{sec:when}

We begin with when spatial relations become predictable. In \Cref{fig:hero}, rising diagonal accuracy mixes seeing later states with training on them. Following any fixed row separates the two: accuracy exceeds chance at call 1, and a frozen early probe improves steadily on later states. Both tests of $U$ survive Holm correction ($p<0.001$), and single-block curves climb similarly without learned weights (\Cref{fig:readability}(a,b)).

\paragraph{A weak training row can resemble a trend.}
At first glance, FLUX also appears to benefit from later training ($T=+5.47$). Inspecting the columns of \Cref{fig:hero}(b), however, shows that this gain comes from a single weak call-2 row followed by a flat plateau. Dropping call 2 from both axes preserves the observation gain ($+15.49$ vs.\ $+16.70$ points on FLUX; $+7.39$ vs.\ $+12.14$ on SD3.5-M) while eliminating $T$ on FLUX ($+0.06$ vs.\ $+5.47$; \Cref{tab:refits}). On SD3.5-M, training rows stay nearly flat throughout ($T=+0.58$), and neither adjusted test of $T$ reaches significance ($p=0.300$ on SD3.5-M; $p=0.0526$ on FLUX).

Comparing an early probe reading a late state ($A_{27}$) against a late probe reading an early state ($A_{72}$) decomposes via grand mean $\mu$ and residual $R_{ij}=A_{ij}-r_i-c_j+\mu$ as
\begin{equation}
 A_{27}-A_{72}=U-T+R_{27}-R_{72}.
 \label{eq:direction}
\end{equation}
On FLUX, forward transfer ($A_{27}$) still beats backward transfer ($A_{72}$), though by less than $U-T$ alone predicts, confirming that reading a clearer state drives the gain.

\paragraph{Training sample and probe capacity.}
Because the development FLUX pool has only 23 informative prompts, the call-2 dip may reflect sample noise or probe capacity. Resampling it 2,000 times confirms call-2 sensitivity widens uncertainty on $T$, while $U$ stays positive in every refit.

Five-fold cross-validation on the larger 256-prompt set (\Cref{tab:capacity}) removes the FLUX call-2 dip altogether. Increasing probe capacity with per-head weights or a multilayer perceptron (MLP) preserves the observation gain ($U=+11.83$ to $+12.69$ on SD3.5-M; $+16.73$ to $+21.71$ on FLUX), though training timing becomes sensitive to capacity on SD3.5-M, where the MLP gains $+3.86$ points from later fitting ($\Delta T=+3.27$, $[0.54,6.13]$). Across all fits, matching $M$ stays small next to reading later, and cross-call ranking stability matches an isotropic geometric baseline (\Cref{app:checks}).

\begin{table*}[!t]
\centering
\caption{\textbf{Accuracy over the full trajectory with frozen and refitted probes.} Pair accuracy (\%) at selected calls. Row 1 averages six development-trained probes; the next five refit and test at each call in five folds, using logit contrast for the first three and block weights for value and displacement. Strips show all 28 calls from a 45\% baseline; $\sigma$ is the pre-update noise level.}
\label{tab:profiles}
\footnotesize
\setlength{\tabcolsep}{0pt}
\renewcommand{\arraystretch}{1.24}
\begin{tabular*}{\textwidth}{@{\extracolsep{\fill}}l*{14}{c}@{}}
\toprule
& \multicolumn{7}{c}{SD3.5-M} & \multicolumn{7}{c}{FLUX}\\
\cmidrule(lr){2-8}\cmidrule(l){9-15}
Readout & 2 & 7 & 14 & 21 & 27 & 28 & Calls 1--28 & 2 & 7 & 14 & 21 & 27 & 28 & Calls 1--28\\
\midrule
Frozen (2--7) & 74.1 & 86.3 & 86.5 & 85.6 & 84.1 & 70.9 & \tracebars{inkblue}{5.84,6.78,7.93,8.60,8.84,9.26,9.60,9.51,9.47,9.79,9.77,9.75,9.76,9.65,9.59,9.53,9.47,9.28,9.28,9.31,9.45,9.48,9.70,9.31,9.31,8.89,9.09,6.01} & 60.9 & 77.6 & 74.5 & 69.8 & 65.1 & 63.2 & \tracebars{inkblue}{3.02,3.69,4.09,5.92,6.82,7.16,7.57,7.69,7.48,7.43,7.43,7.05,6.92,6.87,6.69,6.60,6.33,6.05,5.92,5.65,5.76,5.80,5.75,5.45,5.21,4.98,4.68,4.23}\\
\addlinespace[1pt]\cmidrule(lr){1-15}\addlinespace[1pt]
Block linear & 73.5 & 85.8 & 86.6 & 86.0 & 83.5 & \textbf{77.0} & \tracebars{inkblue}{5.35,6.64,7.53,8.43,8.90,9.16,9.50,9.54,9.64,9.71,9.79,9.90,9.79,9.67,9.71,9.71,9.87,9.69,9.56,9.50,9.54,9.79,9.88,9.92,9.42,9.30,8.96,7.45} & \textbf{68.2} & 85.7 & 85.1 & 82.0 & 78.3 & 75.9 & \tracebars{inkblue}{3.82,5.40,6.09,7.86,9.15,9.51,9.47,9.68,9.61,9.63,9.68,9.61,9.58,9.32,9.11,9.13,8.70,8.63,8.53,8.48,8.60,8.51,8.84,8.68,8.60,8.80,7.74,7.19}\\
Head linear & \textbf{74.2} & \textbf{87.3} & 87.4 & 86.1 & \textbf{84.9} & 76.9 & \tracebars{inkblue}{5.98,6.78,7.95,8.58,8.95,9.25,9.84,9.59,9.75,9.80,9.79,9.85,9.84,9.85,9.84,9.64,9.74,9.67,9.54,9.50,9.56,9.56,9.64,9.66,9.80,9.45,9.27,7.43} & 60.2 & 83.4 & 82.9 & 83.4 & 78.7 & 75.0 & \tracebars{inkblue}{2.86,3.53,5.73,6.98,8.10,8.96,8.94,9.25,8.94,8.89,9.13,9.03,8.84,8.82,8.96,9.15,8.87,8.94,9.13,9.11,8.94,9.03,8.72,8.60,8.48,8.03,7.84,6.98}\\
Block MLP & 70.7 & 85.8 & 86.4 & 85.3 & 84.7 & 74.1 & \tracebars{inkblue}{4.87,5.97,6.83,7.84,8.76,9.43,9.48,9.75,9.92,10.10,9.89,10.01,9.79,9.63,9.68,9.76,9.67,9.69,9.65,9.39,9.37,9.60,9.63,9.86,9.36,9.23,9.24,6.78} & 67.1 & 82.8 & 84.5 & 81.6 & 77.5 & 71.1 & \tracebars{inkblue}{2.30,5.13,6.43,7.77,8.92,8.61,8.78,8.79,9.62,9.65,9.67,9.35,9.32,9.18,9.04,9.07,8.76,8.71,8.57,8.52,8.50,8.29,8.30,8.28,8.20,8.06,7.55,6.07}\\
\addlinespace[2pt]
Value & 70.5 & 83.2 & 83.8 & 84.5 & 82.0 & 73.3 & \tracebars{inkblue}{4.52,5.93,7.33,7.98,8.28,8.88,8.88,9.08,9.09,9.14,8.98,9.16,8.91,9.03,9.19,9.25,9.32,9.19,9.27,8.90,9.19,8.95,9.37,9.16,9.14,8.96,8.61,6.59} & 55.6 & 73.1 & 65.6 & 58.3 & 50.6 & 50.0 & \tracebars{inkblue}{0.80,2.45,2.72,3.70,5.35,6.09,6.55,5.80,5.16,4.90,4.68,5.25,5.01,4.80,3.94,4.20,4.23,4.27,4.01,4.18,3.10,3.77,3.56,3.41,2.60,2.12,1.31,1.16}\\
Displacement & 74.0 & 85.9 & \keyval{87.9} & \keyval{87.9} & 84.2 & 74.9 & \tracebars{rust}{5.94,6.73,7.83,8.87,9.16,9.37,9.51,9.59,9.53,9.85,10.03,10.03,9.93,9.98,10.03,9.92,9.88,10.14,10.17,10.05,9.98,9.96,9.85,9.75,9.48,9.37,9.11,6.96} & 64.5 & \keyval{88.1} & \keyval{88.8} & \keyval{88.6} & \keyval{85.6} & \keyval{83.8} & \tracebars{rust}{3.58,4.54,6.50,8.34,9.61,10.18,10.02,10.23,10.33,10.18,10.16,10.16,10.25,10.18,10.35,10.28,10.25,10.13,10.30,10.13,10.13,10.09,9.92,9.99,9.85,9.61,9.44,9.03}\\
\midrule
$\sigma$ & 0.987 & 0.913 & 0.765 & 0.515 & 0.111 & 0.009 & & 0.988 & 0.921 & 0.785 & 0.558 & 0.195 & 0.105 & \\
\bottomrule
\end{tabular*}
\end{table*}

\subsection{What Makes the Prediction Spatial?}
\label{sec:binding}

Although \Cref{sec:when} shows later states rank draws better, higher accuracy could still reflect omissions or weak separations rather than orientation. We next filter omissions and isolate which stream carries the signal.

\paragraph{From object presence to reversed layouts.}
GenEval judges direction by comparing size-adjusted box offsets against a threshold. Among 1,005 failures where both objects appear, 448 fall below every direction threshold, mixing borderline placements with clear reversals (see visual examples in \Cref{fig:spatial_cases}, \Cref{app:layouts}). Removing these ambiguous cases leaves a strong observation gain in both models ($U=+12.22$ on SD3.5-M; $+25.79$ on FLUX; \Cref{tab:layouts}). Even on exact reversals, the gain remains large on FLUX ($+28.01$) and smaller and noisier on SD3.5-M ($+5.28$), and sweeping $\tau\in\{0.4,0.5,0.6\}$ on a fixed prompt set preserves the pattern.

\paragraph{Noun binding and cross-modal key--query roles.}
Confirming that the signal tracks true layout errors raises the next question: which attention stream encodes it? Replacing keys with those from unrelated-noun prompts sharing the same direction drops call-7 accuracy toward chance at both the selected block and across depth (\Cref{fig:readability}(c,d)), ruling out a generic axis bias. Holding the prompt fixed via \Cref{eq:shared} then tests a tighter null: if text keys depended only on wording ($t_a=t_b=t_r$), sharing keys would preserve rankings while sharing queries would force ties.

SD3.5-M breaks that wording-only baseline (\Cref{tab:swap}): varying only contextual keys (shared queries, Vary $K$) matches native accuracy ($86.01\%$ vs.\ $83.89\%$), while varying only image queries (shared keys, Vary $Q$) drops accuracy to $67.47\%$. FLUX shows the opposite split, with Vary $Q$ ($78.34\%$) beating Vary $K$ ($57.10\%$), though unrelated-noun keys still push both models to chance because keys anchor queries.

On the 50 prompts informative in both models, the paired $Q-K$ gap (SD3.5-M minus FLUX) at operating blocks is $-34.08$ points $[-47.08,-21.25]$ (adjusted $p<0.001$), and layout-only errors preserve each sign ($-15.37$ vs.\ $+23.45$). Averaging across depth keeps SD3.5-M key-dominated ($-14.38$ overall; $-14.37$ layouts) while reducing FLUX's edge to $+6.14$ and $+5.10$ (both CIs still exclude zero), showing its largest query advantage sits at its operating block.

\paragraph{The comparison also depends on the metric.}
Native query and key projections map image and text features into a shared space, while raw hidden states skip this alignment and lose accuracy (\Cref{app:capacity}). Fitting a rank-8 bilinear metric on training folds narrows that gap in opposite ways: on SD3.5-M it lifts hidden states to the native query--key level, while on FLUX replacing the native attention metric hurts accuracy. A separate alignment fit barely changes under noun permutations because it exploits axis structure.

\subsection{Why Do Readouts Diverge Late?}
\label{sec:pooling}

Extending both single-block scores to all 28 calls exposes a puzzle: both rise early (\Cref{tab:late}), yet diverge late despite reading identical queries, keys, heads, and nouns (\Cref{fig:readability}(a,b)).

\begin{table}[!t]
\centering
\caption{\textbf{Two readouts of the same block.} Changes in pair accuracy in points with paired 95\% intervals. At call $j$, $G_j$ is accuracy for displacement minus accuracy for logit contrast. The last row compares their late changes.}
\label{tab:late}
\footnotesize
\setlength{\tabcolsep}{0pt}
\begin{tabular*}{\columnwidth}{@{\extracolsep{\fill}}lcc@{}}
\toprule
Comparison & SD3.5-M & FLUX\\
\midrule
\multicolumn{3}{@{}l}{\emph{Early gain, call 7 minus call 2}}\\
Logit contrast & $+13.68\,[7.78,19.79]$ & $+12.45\,[4.63,20.37]$\\
Displacement & $+17.22\,[11.25,23.33]$ & $+16.56\,[9.47,23.97]$\\
\midrule
\multicolumn{3}{@{}l}{\emph{Difference between readouts}}\\
$G_{28}$ & \keyval{$-4.17$}\,$[-7.64,-0.90]$ & \blueval{$+19.55$}\,$[12.96,26.44]$\\
$G_{28}-G_7$ & \keyval{$-7.36$}\,$[-12.29,-2.43]$ & \blueval{$+11.83$}\,$[4.01,19.96]$\\
\bottomrule
\end{tabular*}
\end{table}

\paragraph{The two scores separate late.}
On SD3.5-M, both readouts stay high through mid-denoising and drop together at call 28 ($G_{28}=-4.17$ points). On FLUX, by contrast, logit contrast fades steadily after call 7 while projected displacement stays high, opening a $+19.55$-point gap at call 28 that reverses which model ranks higher on its own prompts.

To verify that this gap widens late rather than reflecting a static offset, we compare each prompt's readout difference at calls 7 and 28 ($G_{28}-G_7=-7.36$ on SD3.5-M, $+11.83$ on FLUX; adjusted $p=0.039$ and $0.049$; cross-model $p=0.125$). This split matches the weighting mechanism in \Cref{sec:readout}: late in FLUX, unweighted background patches with negligible total attention inject noisy log-ratios into $S_{\rm pos}$, while softmax normalization in $S_{\rm disp}$ concentrates weight on the objects and keeps their centroids separable.

\paragraph{Probe staleness and noise-schedule alignment.}
Before attributing late drops solely to readout geometry, we test two alternatives: stale probe weights and mismatched noise schedules. Five-fold cross-validation across all $28\times28$ call pairs (\Cref{tab:profiles}) shows refitting at call 28 recovers only part of SD3.5-M's frozen drop ($77.0\%$ vs.\ $70.9\%$), and matched diagonals still dip across linear, head-linear, and MLP probes. On SD3.5-M, this dip spans 23 of 24 blocks without clipping or rescaling (\Cref{app:temporal}); on FLUX, refitted displacement holds $83.8\%$ vs.\ $75.9\%$ for logit contrast, mirroring the single-block split.

Aligning noise levels $\sigma$ does not close the shared-range gap: interpolating SD3.5-M onto FLUX's schedule nudges mean absolute gaps from $12.90$ to $13.30$ points (frozen) and $2.97$ to $3.28$ (refitted; \Cref{app:temporal}). Instead, $\sigma$ explains the terminal split: SD3.5-M's final step ($\sigma=0.009$) lies well below FLUX's floor ($\sigma=0.105$), so its abrupt drop has no matched-noise counterpart in FLUX.

\subsection{Does Reading Later Improve Selection?}
\label{sec:validation}
Pair accuracy credits every ordered pair, yet inference returns only one image, so reordering two losing draws changes nothing. We therefore test best-of-four selection on all 256 prompts (\Cref{tab:timing}). Running four draws to call $j$ and finishing only the winner costs $4j+(28-j)=28+3j$ guided calls (two passes per call on SD3.5-M, one on FLUX, excluding scoring and decoding); deterministic sampling evaluates every choice directly from stored final images.

\begin{table}[t]
\centering
\caption{\textbf{Best-of-four success on all 256 prompts.} Entries give $D_4$ (\%) for the frozen call-7 probe ($F$), logit contrast ($L$), and displacement ($D$). Bottom rows give a uniform draw ($p$), a noise-only probe, and the oracle ($C_4$). Cost counts guided calls.}
\label{tab:timing}
\footnotesize
\setlength{\tabcolsep}{0pt}
\renewcommand{\arraystretch}{1.14}
\begin{tabular*}{\columnwidth}{@{\extracolsep{\fill}}cc*{6}{c}@{}}
\toprule
& &\multicolumn{3}{c}{SD3.5-M}&\multicolumn{3}{c}{FLUX}\\
\cmidrule(lr){3-5}\cmidrule(l){6-8}
Read at $j$ & Cost & $F$ & $L$ & $D$ & $F$ & $L$ & $D$\\
\midrule
1 &31&32.81&30.08&30.08&21.88&24.22&21.88\\
2 &34&34.77&32.81&33.59&24.61&26.56&27.73\\
4 &40&40.62&38.28&38.67&28.12&\textbf{29.30}&29.69\\
7 &49&\textbf{42.19}&\textbf{41.80}&\blueval{44.14}&\textbf{30.47}&28.91&\blueval{32.03}\\
28 &112&33.59&37.50&34.77&25.00&25.00&31.25\\
\midrule
$p$ &28&\multicolumn{3}{c}{22.07}&\multicolumn{3}{c}{20.12}\\
Noise &28&\multicolumn{3}{c}{24.61}&\multicolumn{3}{c}{21.09}\\
$C_4$ &112&\multicolumn{3}{c}{50.00}&\multicolumn{3}{c}{39.84}\\
\bottomrule
\end{tabular*}
\end{table}

\begin{table}[!tb]
\centering
\caption{\textbf{Which scorer selects a success?} $D_4$ (\%) on the same 256 pools. Positive $\Delta$ favors call-7 logit contrast over the row (paired 95\% intervals in points). ABSS is attention-based seed selection; VQA is VQAScore. Numbers after scorers give preview calls.}
\label{tab:external}
\footnotesize
\setlength{\tabcolsep}{0pt}
\renewcommand{\arraystretch}{1.10}

\begin{tabular*}{\columnwidth}{@{\extracolsep{\fill}}lcccc@{}}
\toprule
& \multicolumn{2}{c}{SD3.5-M} & \multicolumn{2}{c}{FLUX}\\
\cmidrule(lr){2-3}\cmidrule(l){4-5}
Readout & $D_4$ & $\Delta$ [95\% CI] & $D_4$ & $\Delta$ [95\% CI]\\
\midrule
\multicolumn{5}{@{}l}{\emph{Internal readouts at call 7}}\\
Logit & 41.80 & --- & 28.91 & ---\\
Projected & \blueval{44.14} & $-$2.3\,[$-$5.1,0.0] & \blueval{32.03} & \blueval{$-$3.1}\,[$-$6.3,$-$0.4]\\
Euclidean & 33.98 & +7.8\,[3.5,12.1] & 26.56 & +2.3\,[$-$0.8,5.9]\\
ABSS & 26.17 & +15.6\,[10.2,21.1] & 21.48 & +7.4\,[2.7,12.1]\\
Frozen & \underline{42.19} & $-$0.4\,[$-$2.3,1.2] & \underline{30.47} & $-$1.6\,[$-$4.7,1.6]\\
\addlinespace[2pt]\multicolumn{5}{@{}l}{\emph{Decoded previews}}\\
CLIP 2 & 21.09 & +20.7\,[14.8,27.0] & 16.41 & +12.5\,[7.8,17.2]\\
VQA 2 & 21.29 & +20.5\,[14.7,26.4] & 19.34 & +9.6\,[5.1,14.3]\\
CLIP 4 & 17.97 & +23.8\,[18.0,29.7] & 21.09 & +7.8\,[3.1,12.5]\\
VQA 4 & 28.91 & +12.9\,[7.8,18.0] & 26.17 & +2.7\,[$-$1.6,7.0]\\
CLIP 7 & 23.83 & +18.0\,[12.1,23.8] & 21.09 & +7.8\,[3.1,12.5]\\
VQA 7 & 32.42 & +9.4\,[4.3,14.5] & 26.95 & +2.0\,[$-$2.0,5.9]\\
\addlinespace[2pt]\multicolumn{5}{@{}l}{\emph{Finished images}}\\
CLIP & 28.52 & +13.3\,[8.2,18.8] & 22.66 & +6.3\,[1.6,10.9]\\
VQA & 36.33 & +5.5\,[0.8,10.2] & 28.91 & +0.0\,[$-$4.3,4.3]\\
\bottomrule
\end{tabular*}
\end{table}

\paragraph{Which switches matter?}
Waiting from call 2 to call 7 lifts best-of-four success, with most gains arriving by call 4. It changes the frozen probe's pick on 111 SD3.5-M and 137 FLUX prompts; most switches preserve the outcome, while the rest favor gains by 24 to 5 and 23 to 8, raising $D_4$ by $+7.42$ $[3.52,11.33]$ and $+5.86$ $[1.56,10.16]$ points, with uncertain increments after call 4.

\paragraph{What changes the winner?}
The readout advantage from \Cref{sec:pooling} carries directly into selection. Over random ($p=22.07\%, 20.12\%$) and noise-only ($24.61\%, 21.09\%$) baselines toward the oracle ($C_4=50.00\%, 39.84\%$), call-7 projected displacement leads early selection ($44.14\%, 32.03\%$), beating undirected Euclidean distance ($33.98\%, 26.56\%$), which ties reversals. By call 28, the frozen probe degrades in both models ($33.59\%$ and $25.00\%$), while FLUX displacement holds at $31.25\%$.

\paragraph{How much does a finished image add?}
Finally, we ask whether decoding early previews or reranking finished images outperforms internal scoring (\Cref{tab:external}), benchmarking CLIP \citep{radford2021learning,hessel2021clipscore}, VQAScore \citep{lin2024evaluating}, and undirected attention-based seed selection (ABSS; $26.17\%$ and $21.48\%$). Early decoded previews trail internal readouts because blurry latents obscure spatial orientation. At 43.75\% of the calls (49 vs.\ 112), call-7 logit contrast matches final VQAScore on FLUX ($28.91\%$) and exceeds it on SD3.5-M ($41.80\%$ vs.\ $36.33\%$), though neither passes Holm correction.

%% file: sections/05_conclusion.tex
\section{Conclusion and Discussion}
\label{sec:conclusion}

Same-prompt trajectory pairs, fixed-predictor transfer, post-hoc stream swaps, and single-block readouts clarify \emph{when} and \emph{how} spatial relations become predictable in SD3.5-M and FLUX. Predictability rises early even on reversed layouts, concentrates in opposite modalities across models, and remains accessible to attention centers late even as local preferences fade.

\paragraph{Implications for probing, guidance, and seed pruning.}
First, probing should test frozen predictors on fixed pairs and compare readouts on identical activations before inferring lost evidence, using $\sigma$ to separate shared-range gaps from SD3.5-M's terminal drop ($0.009$ vs.\ $0.105$). Second, because spatial binding favors text keys on SD3.5-M but image queries on FLUX, spatial guidance should target each backbone's active modality rather than transferring interventions blindly. Third, training-free displacement captures most best-of-four headroom by call 7 ($44.14\%$, $32.03\%$ at 43.75\% compute, 49 vs.\ 112 calls), matching or beating final VQAScore without decoding for lightweight pruning or steering. The same framework extends to attribute binding or counting.

\paragraph{Limitations.}
We study two-object GenEval relations under 28-step Euler sampling in SD3.5-M and FLUX. Labels inherit GenEval's detector and thresholds (448 of 1,005 two-object failures are ambiguous; \Cref{app:layouts}), block choice uses a small development pool, and swaps are observational; multi-object, non-axis, and stochastic settings remain open.

%% file: sections/06_appendix.tex
\newpage
\appendix
\onecolumn

\setlength{\textfloatsep}{7pt plus 1pt minus 1pt}
\setlength{\intextsep}{8pt plus 1pt minus 1pt}
\setlength{\abovecaptionskip}{5pt}
\setlength{\belowcaptionskip}{3pt}
\renewcommand{\arraystretch}{1.13}
\raggedbottom
\section*{\Large Appendix}
\section{Reproducing the Temporal Comparisons}
\label{app:repro}

\paragraph{Prompt construction.}
We enumerate pairs of distinct objects from the 80 GenEval classes. After accounting for inverse descriptions, we discard triples found in the 50,000 training or 2,212 test records and exclude unordered pairs used in earlier spatial panels. We sort the remaining pairs by a fixed hash and cycle through the four directions, using each unordered pair once. Both models use the same 1,024 new seeds.

\paragraph{Sampling and attention.}
We freeze both models in BF16. SD3.5-M uses classifier-free guidance of 4.5 with an empty negative prompt and 256 T5 tokens after 77 CLIP tokens. FLUX uses distilled guidance of 3.5 with no separate unconditional pass and 512 T5 tokens. We identify nouns by T5 character offsets, adding 77 token positions for SD3.5-M. We record conditional attention with each model's native normalization and position encoding. The two selected blocks each have 24 heads and 4,096 image queries. Block indices start at zero and call indices at one. Replaying all 2,048 trajectories reproduced the first seven block scores and the final pixels.

\paragraph{Fitting a row of the matrix.}
We use all 24 joint blocks of SD3.5-M or all 19 dual-stream blocks of FLUX. For each prompt, we center each feature across the four draws. We divide by the training standard deviation (floor $10^{-7}$), clip to $[-5,5]$, and rescale to a total training variance of 64. The logistic ranker has one coefficient per block, no intercept, and $C=0.01$. Each orientation of a pair receives weight $1/(2|\mathcal P_c|)$. We group all draws and calls by prompt. The head-linear variant retains one feature per head per block. The MLP uses 16 $\tanh$ hidden units with biases and a linear output. We take 80 full-batch Adam steps with learning rate and weight decay both set to $0.01$ and average over three paired initializations.

\begin{table}[ht]
\centering
\caption{\textbf{Transfer in both directions and the choice of features.} The upper panel gives block-linear results on $n$ informative prompts ($A_{ij}$ in \%, contrasts in points). The lower panel gives five-fold call-7 accuracy (\%) and paired differences in points. QK uses query--key logits. All except cosine and QK mean use log-mean affinities. $m$ counts prompts with a multi-token noun.}
\label{tab:replica}
\footnotesize
\renewcommand{\arraystretch}{1.13}
\setlength{\tabcolsep}{0pt}
\begin{tabular*}{\textwidth}{@{\extracolsep{\fill}}lccccccc@{}}
\toprule
Model and pool & $n$ & Train $T$ & Test $U$ & Match $M$ & $A_{27}$ & $A_{72}$ & $R_{27}-R_{72}$\\
\midrule
SD original & 47 & $+0.6\,[-0.8,2.0]$ & $+8.2\,[0.4,16.5]$ & $-0.2\,[-0.8,0.5]$ & 85.1 & 77.5 & $+0.1\,[-2.3,2.5]$\\
FLUX original & 23 & $+7.3\,[0.7,14.6]$ & $+18.2\,[2.2,33.5]$ & $+0.4\,[-1.5,2.3]$ & 67.4 & 58.3 & $-1.8\,[-6.4,3.1]$\\
SD new & 120 & $+0.6\,[-0.5,1.7]$ & $+12.1\,[6.7,17.7]$ & $+0.2\,[-0.3,0.6]$ & 85.2 & 74.2 & $-0.6\,[-2.1,0.8]$\\
FLUX new & 81 & $+5.5\,[0.9,10.3]$ & $+16.7\,[9.3,24.2]$ & $-0.3\,[-1.7,1.2]$ & 72.0 & 63.5 & $-2.7\,[-5.4,-0.1]$\\
\bottomrule
\end{tabular*}
\par\smallskip
\begin{tabular*}{\textwidth}{@{\extracolsep{\fill}}lcccccccc@{}}
Model & $m$ & Cosine & Hidden & Value & QK mean & QK & QK $-$ Hidden & QK $-$ Value\\
\midrule
SD & 167 & 62.43 & 61.46 & 83.19 & 85.56 & 85.83 & $+24.4\,[16.9,31.8]$ & $+2.6\,[-0.6,5.9]$\\
FLUX & 167 & 61.93 & 62.76 & 73.15 & 85.70 & 85.70 & $+22.9\,[14.4,31.7]$ & $+12.6\,[4.0,21.0]$\\
\bottomrule
\end{tabular*}
\end{table}

\paragraph{Separating training and test uncertainty.}
The asymmetric transfer in \Cref{tab:replica} depends in part on which prompts inform the first fit. We resample training and test prompts independently, keeping all draws and calls together. On the fixed FLUX test set, 188 of 2,000 call-2 fits fall below chance, compared with 7 call-3 fits. Holding columns 2--7 fixed, the row-7 advantage over row 3 is $+0.39$ points $[-1.80,2.76]$. The slope over rows 3--7 is $+0.02$ points per call $[-0.51,0.57]$. The shorter window in \Cref{tab:refits} also drops column 2.

\paragraph{Matching supervision size.}
We group prompts by normalized text in five folds (seed 502202). In each fold, we draw 100 training subsets matching the original number of informative prompts. On FLUX the central 95\% ranges are $[-2.03,3.96]$ for $T$ and $[14.53,21.99]$ for $U$. The matched subsets yield $84.41\%$ at $A_{77}$, compared with $77.88\%$ for the development fit. The choice of prompts matters even at fixed sample size. On SD3.5-M the MLP retains a gain from row 3 to row 7 ($+3.72$ points $[1.03,6.47]$).

\paragraph{Selection baselines.}
The noise probe uses 64 channel statistics with folds grouped by prompt. We apply CLIP-B/32 \citep{radford2021learning,hessel2021clipscore} and VQAScore \citep{lin2024evaluating} to the decoded preview $\hat z_j=z_j-\sigma_jv_j$, where $v_j$ is the guided velocity, or to all four finished images. Of the six paired tests in \Cref{tab:external}, only logit contrast versus final CLIP on SD3.5-M survives Holm correction.

\clearpage
\section{Checking a Prediction Against Its Outcome}
\label{app:checks}

\begin{figure}[!ht]
\centering
\includegraphics[width=\textwidth]{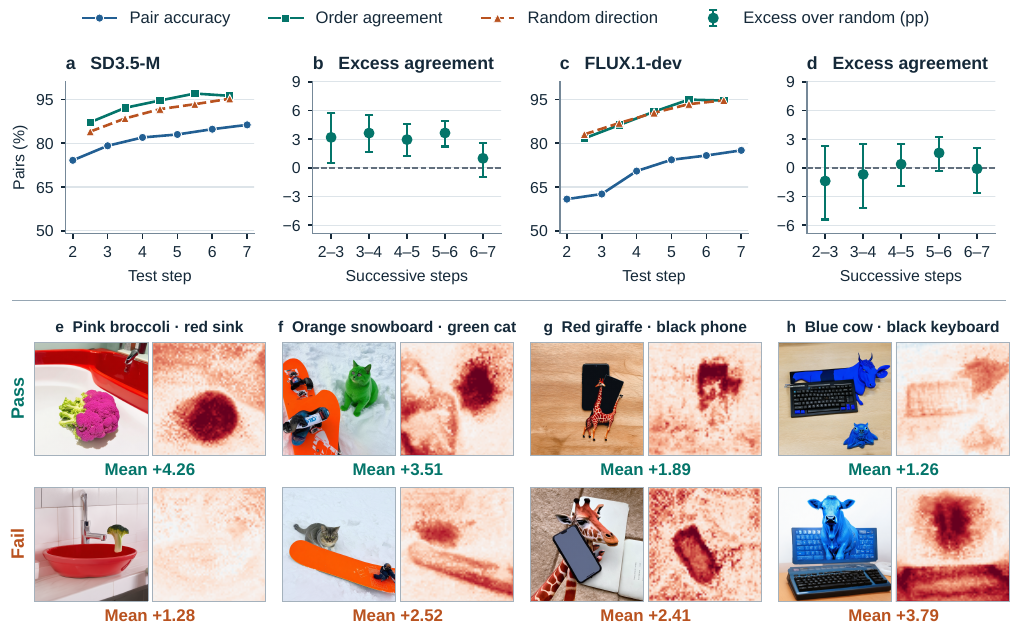}
\caption{\textbf{Agreement and accuracy.} \textbf{(a,c)} Pair accuracy and order agreement averaged over probes fitted at calls 2--7. Triangles give isotropic expectations. \textbf{(b,d)} Excess agreement with paired 95\% intervals. \textbf{(e--h)} Call-7 maps $g_{\rm attr}(q)$ replace $u_\delta$ in $g(q)$ with $\tanh((o_h-\bar o_h)/2)$ for noun contrast $o_h$ and $b_h$ with color contrast. Red marks local agreement on a shared column scale.}
\label{fig:stability}
\end{figure}

\paragraph{Geometric baseline for agreement.}
Let $d_j$ be the processed feature difference for a success and a failure at call $j$. An isotropic linear readout preserves their order with probability $1-\arccos(\langle d_j,d_{j+1}\rangle/(\|d_j\|\,\|d_{j+1}\|))/\pi$ \citep{charikar2002similarity}. Averaging within prompts, then over prompts and training calls, accounts for nearly all observed agreement at calls 6 and 7 (\Cref{fig:stability}(a)--d). Without ties, agreement $G$ and accuracies $a,b$ imply an accuracy of $(G+a+b-1)/(2G)$ on stable pairs. Does history improve prediction given the current gap?

\begin{table}[!ht]
\centering
\caption{\textbf{Does ranking history help?} Excess gives agreement at calls 6 and 7 above the isotropic baseline in points (95\% intervals). The last columns give reductions in log loss in nats (90\% intervals for equivalence on the transfer fit).}
\label{tab:history}
\footnotesize
\setlength{\tabcolsep}{0pt}
\begin{tabular*}{\textwidth}{@{\extracolsep{\fill}}lcccccc@{}}
\toprule
Model & Pairs & Observed (\%) & Random (\%) & Excess & Transfer fit & Five folds\\
\midrule
SD3.5-M &392&96.23&95.23&$+1.00\,[-0.97,2.62]$&$+0.00060\,[-0.00201,0.00322]$&$-0.00167$\\
FLUX&264&94.60&94.70&$-0.10\,[-2.59,2.06]$&$-0.00115\,[-0.00499,0.00268]$&$-0.00775$\\
\bottomrule
\end{tabular*}
\end{table}

\paragraph{Conditioning on the current margin.}
We regress the fraction of calls 2--6 agreeing with call 7 on the absolute call-7 single-block gap divided by the pool standard deviation. Adding the residual to a unit-weighted logistic calibrator raises loss in both five-fold fits (\Cref{tab:history}). Both transfer intervals fit inside the post hoc margin of $\pm0.005$ nats, though neither fits inside $\pm0.002$; piecewise-linear adjustment shifts the FLUX lower endpoint to $-0.00581$. Local agreement can also favor a failure: both objects appear in each draw in \Cref{fig:stability}e--h, and noun and color preferences agree more strongly in the successful draw in panels e,f and in the failed draw in g,h.

\clearpage
\section{From Attention Maps to Layout Labels}
\setlength{\intextsep}{5pt}
\label{app:layouts}

\begin{figure}[!ht]
\begin{minipage}[c]{0.485\textwidth}
\centering
\includegraphics[width=\linewidth]{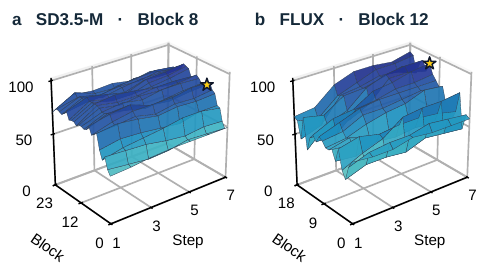}
\caption{\textbf{Block choice on development prompts.} Height and color show $\mathrm{Pair}_{\rm bind}$ (\%). Stars mark blocks 8 and 12 at call 7.}
\label{fig:block_scan}
\end{minipage}\hfill
\begin{minipage}[c]{0.48\textwidth}
\paragraph{Development block scan.}
We scan all blocks at calls 1--14 on the original 100 prompts (\Cref{fig:block_scan} shows the early calls). $\mathrm{Pair}_{\rm bind}$ pools 89 SD3.5-M and 45 FLUX pairs with both objects present from 33 and 15 prompts. We fix one block per model before sampling the independent panel, where prompts carry equal weight. On 64 additional directed relations absent from GenEval, SD3.5-M logit contrast ranks 51 of 63 layout pairs correctly and selects 30 successes, compared with 21 for preview CLIP and 25 for final CLIP.
\end{minipage}
\end{figure}

\begin{figure}[!ht]
  \centering
  \includegraphics[width=\textwidth]{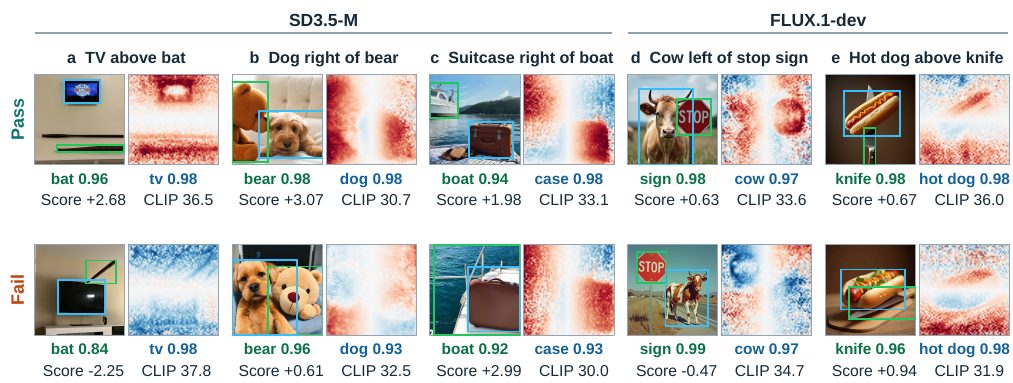}
\caption{\textbf{A reversal and a small separation produce different errors.} Each success (top) and failure (bottom) appears beside its call-7 map $g(q)$. Red supports the request and blue opposes it, on a shared scale within each column. Logit contrast ranks the reversal lower in \textbf{(a,b,d)} and favors the failure in \textbf{(c,e)}. Panel \textbf{(b)} shows a two-object SD3.5-M reversal pair (\emph{dog right of teddy bear}) where both scores stay positive ($+3.07$ vs.\ $+0.61$), yet the correct layout still ranks higher.}
  \label{fig:spatial_cases}
\end{figure}

\noindent For center offset $\delta$ and summed box sizes $s$, GenEval uses the top box above $0.3$ per class and computes $d_k=\mathrm{sign}(\delta_k)\max(|\delta_k|-0.1s_k,0)/\|\delta\|_2$. In \Cref{fig:spatial_cases}(e) the hot dog center is above the knife. With $\delta=(-108.5,-152)$ and $s=(1485,818)$, $d_y=-0.376$ falls short of $d_y<-0.5$. Panel (c) also misses its threshold ($d_x=0.156$). We reproduced all 3,104 labels from stored boxes and separate these layout errors from omissions in \Cref{tab:t1_ladder}.

\begin{table}[!ht]
  \centering
  \caption{\textbf{Selection on the 100 development prompts.} $L_{\rm m}$ and $L_{\rm w}$ count omissions and layout errors selected when a success was available. Both use all prompts as the denominator and sum to $C_4-D_4$. NFE counts guided calls. Bold marks the highest $D_4$ and $\mathrm{Pair}_{\rm bind}$ per model.}
  \label{tab:t1_ladder}
  \footnotesize
  \renewcommand{\arraystretch}{1.08}
  \setlength{\tabcolsep}{0pt}
  \begin{tabular*}{\textwidth}{@{\extracolsep{\fill}}llcccccc@{}}
    \toprule
    & & \multicolumn{3}{c}{SD3.5-M ($p{=}27.0$, $C_4{=}55.0$)} & \multicolumn{3}{c}{FLUX ($p{=}21.5$, $C_4{=}34.0$)} \\
    \cmidrule(lr){3-5} \cmidrule(lr){6-8}
    Readout & Stage (NFE) & $D_4$ ($D_4{-}p$) & $L_{\mathrm{m}}/L_{\mathrm{w}}$ & $\mathrm{Pair}_{\mathrm{bind}}$ [95\% CI] & $D_4$ ($D_4{-}p$) & $L_{\mathrm{m}}/L_{\mathrm{w}}$ & $\mathrm{Pair}_{\mathrm{bind}}$ [95\% CI] \\
    \midrule
    ABSS (DiT) & 7 (49) & 32.0 (+5.0) & 9.0 / 14.0 & 56.2 [43.7, 68.6] & 18.0 ($-$3.5) & 8.0 / 8.0 & 44.4 [30.0, 60.7] \\
    Centroid distance & 7 (49) & 37.0 (+10.0) & 6.0 / 12.0 & 68.5 [55.3, 80.6] & 24.0 (+2.5) & 5.0 / 5.0 & 62.2 [42.3, 81.2] \\
    Projected displacement & 7 (49) & \textbf{45.0 (+18.0)} & 3.0 / 7.0 & \textbf{84.3 [73.8, 93.3]} & \textbf{29.0 (+7.5)} & 4.0 / 1.0 & 88.9 [69.8, 100] \\
    Logit contrast ($S_{\mathrm{pos}}$) & 7 (49) & 42.0 (+15.0) & 4.0 / 9.0 & 79.8 [68.8, 89.4] & \textbf{29.0 (+7.5)} & 4.0 / 1.0 & \textbf{91.1 [75.4, 100]} \\
    \midrule
    GenEval Detector$^\dagger$ & 7 (49) & 35.0 (+8.0) & 7.5 / 12.5 & 60.1 & 27.4 (+5.9) & 3.0 / 3.6 & 71.1 \\
    VQAScore-contrast & 7 (49) & 32.0 (+5.0) & 8.0 / 15.0 & 55.1 & 25.0 (+3.5) & 6.0 / 3.0 & 80.0 \\
    CLIP-B/32 & Final (112) & 29.0 (+2.0) & 9.0 / 17.0 & 51.7 & 26.0 (+4.5) & 2.0 / 6.0 & 48.9 \\
    VQAScore & Final (112) & 42.0 (+15.0) & 1.0 / 12.0 & 67.4 & 23.0 (+1.5) & 4.0 / 7.0 & 53.3 \\
    \bottomrule
    \multicolumn{8}{@{}l@{}}{\scriptsize $^\dagger$Mask2Former on previews with uniform tie breaking. Choosing the first tied candidate gives $40.0\%$ and $29.0\%$ instead.}
  \end{tabular*}
\end{table}

\clearpage
\section{Comparing Image and Text Features in a Common Metric}
\label{app:capacity}

\begin{figure}[!ht]
\centering
\includegraphics[width=\textwidth]{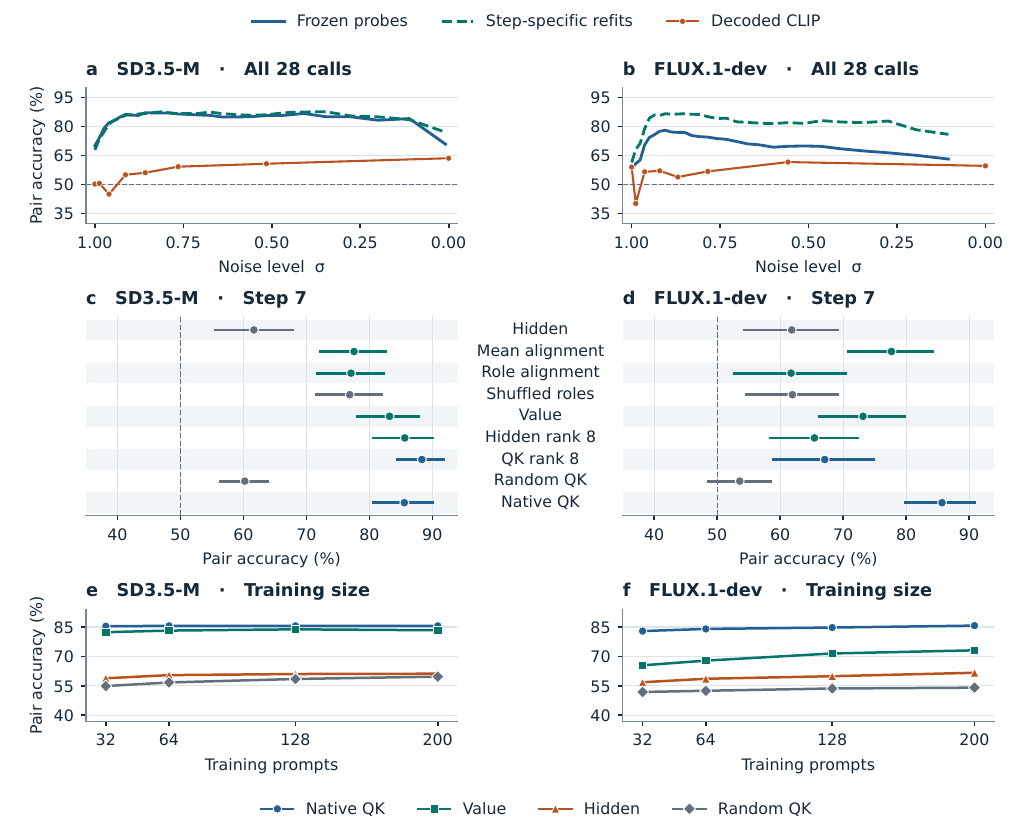}
\caption{\textbf{Noise level, feature metric, and training size.} \textbf{(a,b)} Pair accuracy as noise decreases for six averaged development probes, five-fold refits, and CLIP on previews and final images. \textbf{(c,d)} Call-7 accuracy with pointwise 95\% intervals. \textbf{(e,f)} Nested subsets averaged over ten shared random orders at each size.}
\label{fig:projections}
\end{figure}

\paragraph{Fixed and aligned features.}
We hold call, coordinates, and noun spans fixed across metrics (\Cref{fig:projections}(c,d)). We reshape hidden states into heads or apply value projections, then use native query--key (QK) normalization and FLUX rotary embeddings. Random weights and biases are drawn once per block and stream from $[-1/\sqrt d,1/\sqrt d]$ at width $d$. One orthogonal fit \citep{schonemann1966orthogonal} aligns centered image and text means per fold, while a second aligns the directed image moment with the noun-vector difference. Shuffling text differences across same-direction training prompts barely affects the second fit because it can exploit the shared axis.

\paragraph{Matched bilinear fits.}
We form unit vectors $x,t$ from full block inputs or concatenated QK channels. In each block we average $\overline{xt^\top}_{\rm pass}-\overline{xt^\top}_{\rm fail}$ over informative training prompts and truncate its singular value decomposition to rank 8. This gives $B$ with two $d\times8$ factors ($d=1536$ or $3072$), and we fit one weight per block on $x^\top Bt$ in training folds. With this metric on both inputs, the QK advantage over hidden states is $+2.71$ points $[-0.14,5.90]$ on SD3.5-M and $+1.65$ $[-4.94,8.02]$ on FLUX. Keeping the native QK metric shifts these gaps to $-0.07$ $[-3.54,3.40]$ and $+20.27$ $[12.35,28.19]$, and the native FLUX advantage persists across training sizes (\Cref{fig:projections}f).

\clearpage
\section{Spatial Controls and Paired Inference}
\label{app:temporal}

\begin{figure}[!ht]
  \centering
  \includegraphics[width=\textwidth]{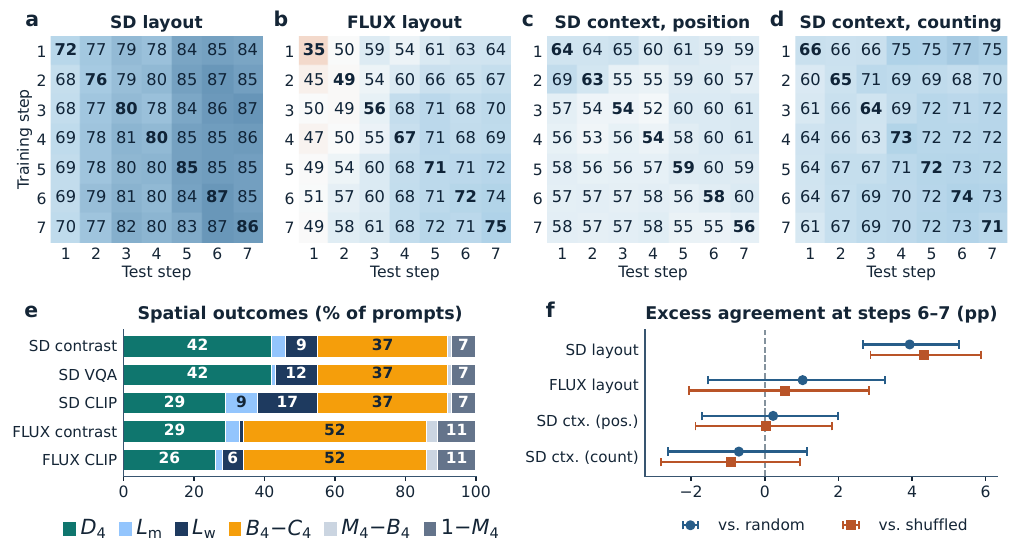}
  \caption{\textbf{Development controls.} \textbf{(a--d)} Pair accuracy (\%) by training row and observation column. Context uses 12 principal components per stream fitted on pooled SD3.5-M block-8 features within folds. \textbf{(e)} $M_4$ requires both objects anywhere in the pool and $B_4$ requires both in one image. \textbf{(f)} Excess agreement with paired 95\% intervals.}
  \label{fig:emergence}
\end{figure}

\begin{table}[!ht]
\centering
\caption{\textbf{Do other scores improve with observation time?} Effects in points over calls 2--7 with one weight per block in the folds of \Cref{tab:capacity}. Value compares projected image and text features before aggregation. ABSS pools attention over locations, smooths along text with a Gaussian ($\sigma=1$, radius 2), and averages over noun spans.}
\label{tab:alternatives}
\footnotesize
\setlength{\tabcolsep}{0pt}
\begin{tabular*}{\textwidth}{@{\extracolsep{\fill}}llccc@{}}
\toprule
Generator & Input & Training $T$ & Observation $U$ & Matching $M$\\
\midrule
SD3.5-M & Displacement & $+0.37\,[-0.68,1.52]$ & $+12.11\,[6.55,17.79]$ & $+0.07\,[-0.35,0.49]$\\
 & Value & $+0.88\,[-0.50,2.30]$ & $+10.72\,[5.20,16.26]$ & $-0.21\,[-0.79,0.38]$\\
 & ABSS & $+3.30\,[-2.09,8.73]$ & $-2.75\,[-9.41,4.03]$ & $+1.55\,[-0.16,3.26]$\\
\addlinespace[2pt]
FLUX & Displacement & $+3.05\,[0.96,5.14]$ & $+23.11\,[16.39,30.09]$ & $+0.74\,[-0.33,1.78]$\\
 & Value & $+4.30\,[-1.90,10.44]$ & $+14.66\,[6.84,22.45]$ & $+0.91\,[-0.75,2.59]$\\
 & ABSS & $+1.66\,[-4.70,8.20]$ & $+0.07\,[-7.25,7.29]$ & $+1.89\,[-0.58,4.33]$\\
\bottomrule
\end{tabular*}
\end{table}

\noindent Spatial pooling in \Cref{fig:emergence}(c,d) removes the axis. At matched capacity (\Cref{tab:alternatives}), both directional scores improve with observation time, whereas the estimate for pooled attention is close to zero on FLUX.

\paragraph{Reference draws and family-wise inference.}
We check the diagonal of all 16 moment--key combinations against native mean logits. For unrelated keys we average over same-fold donors with the same direction and disjoint nouns, with intervals conditioned on the donor bank. The 27-test Holm family includes 12 tests per model: both early gains, each against mass pooling, late gap change, own versus shared keys, shared versus unrelated keys, $K$ versus chance, and four $Q-K$ contrasts crossing block choice with error subset. Three paired tests compare models on key-sharing cost, late change, and the selected-block $Q-K$ gap. Neither gain over mass pooling survives adjustment.

\paragraph{Final-call diagnostics.}
From call 27 to 28 on SD3.5-M, accuracy falls in 23 of 24 blocks and 517 of 576 heads. The call-7-scaled root mean square shifts from 1.045 to 1.033 and clipping from 0.34\% to 0.39\%. Refitting at 28 improves on the call-7 fit by $+7.01$ points $[2.43,11.60]$ on SD3.5-M and $+7.10$ $[-0.82,15.02]$ on FLUX. Linearly interpolating SD3.5-M at the 28 FLUX noise levels without extrapolation changes mean absolute gaps from 12.90 to 13.30 points (frozen) and 2.97 to 3.28 (refitted).